\pdfoutput=1
\documentclass[letterpaper, 10 pt, conference]{ieeeconf}

\IEEEoverridecommandlockouts
\ifdefined\pdfobjcompresslevel \pdfobjcompresslevel=0 \fi

\usepackage{amsmath}
\usepackage{amssymb}

\usepackage{amsthm}
\usepackage{graphicx}
\usepackage{booktabs}
\usepackage{multirow}
\usepackage{url}
\usepackage{cite}
\usepackage{array}
\usepackage{booktabs}
\usepackage{booktabs}
\usepackage{capt-of}     
\newsavebox{\tabEnc}
\newsavebox{\tabObs}
\newlength{\figW}
\newlength{\panelGap}     

\usepackage[table]{xcolor} 
\usepackage{booktabs}
\usepackage{multirow}
\definecolor{mokbg}{RGB}{228,239,252}

\newcommand{\res}[2]{$#1$\,{\scriptsize\color{black!55}$\pm$\,$#2$}}
\newcommand{\resbest}[2]{$\mathbf{#1}$\,{\scriptsize\color{black!55}$\pm$\,$#2$}}
\newcommand{\ressecond}[2]{\underline{$#1$}\,{\scriptsize\color{black!55}$\pm$\,$#2$}}

\newtheorem{proposition}{Proposition}

\newcommand{\tsk}[1]{\texttt{\footnotesize #1}}

\makeatletter
\long\def\@makecaption#1#2{%
\ifx\@captype\@IEEEtablestring
\begin{center}{\footnotesize #1}\\{\footnotesize #2}\end{center}%
\@IEEEtablecaptionsepspace
\else
\@IEEEfigurecaptionsepspace
\setbox\@tempboxa\hbox{\footnotesize #1.~~ #2}%
\ifdim \wd\@tempboxa >\hsize%
\setbox\@tempboxa\hbox{\footnotesize #1.~~ }%
\parbox[t]{\hsize}{\footnotesize \noindent\unhbox\@tempboxa#2}%
\else%
\ifcenterfigcaptions \hbox to\hsize{\footnotesize\hfil\box\@tempboxa\hfil}%
\else \hbox to\hsize{\footnotesize\box\@tempboxa\hfil}%
\fi\fi\fi}
\makeatother

\newcommand{\R}{\mathbb{R}}
\newcommand{\norm}[1]{\lVert #1 \rVert}

\newcommand{\simplex}{\Delta^{J}}
\newcommand{\bignorm}[1]{\left\lVert #1 \right\rVert}

\newcommand{\sg}{\mathrm{sg}}
\newcommand{\stdev}{\mathrm{std}}
\newcommand{\sparsemax}{\mathrm{sparsemax}}

\title{\LARGE \bf
MoK: A Mixture of Koopman Operators for Learning Visuomotor Policies}

\author{Sujosh Nag$^{*}$, Kaito Namatame, Riad Ahmed, Moniruzzaman Akash,\\
Meisam Khorshidi, and Momotaz Begum%
\thanks{Dept. of Computer Science, University of New Hampshire, USA.
\{sujosh.nag, kaito.namatame, riad.ahmed, moniruzzaman.akash,
meisam.khorshidi, momotaz.begum\}@unh.edu.}%
\thanks{$^{*}$Corresponding author.}}

\let\oldthebibliography\thebibliography
\renewcommand{\thebibliography}[1]{%
  \oldthebibliography{#1}%
  \setlength{\itemsep}{0pt plus 0.3pt}%
  \setlength{\parsep}{0pt}%
  \setlength{\topsep}{2pt}}

\makeatletter
\def\section{\@startsection{section}{1}{\z@}{1.8ex plus 1ex minus 0.5ex}%
{0.6ex plus 0.5ex minus 0ex}{\normalfont\normalsize\centering\scshape}}%
\def\subsection{\@startsection{subsection}{2}{\z@}{1.6ex plus 0.8ex minus 0.4ex}%
{0.5ex plus 0.4ex minus 0ex}{\normalfont\normalsize\itshape}}%
\makeatother

\makeatletter
\def\@listI{\leftmargin\leftmargini \topsep 3pt \parsep 0pt \itemsep 2pt}
\let\@listi\@listI
\makeatother

\begin{document}

\maketitle
\thispagestyle{empty} \pagestyle{empty}

\begin{abstract}
A Koopman policy replaces a nonlinear visuomotor map with a linear operator on the latent, a vector of learned coordinates larger than the observation.
A step then costs one matrix--vector product.
Existing policies fit a single operator that must describe every regime of a long-horizon manipulation skill.
Because that fit sets no bound on how far one step can magnify an error, the prediction drifts over hundreds of open-loop steps.
We present MoK, a Mixture of Koopman operators, built on the hypothesis that a manipulation skill is piecewise linear.
A gate reads the latent at every step and composes an operator, with sparse weights, from a bank of Koopman operators that MoK trains for the task.
The operators in the bank rotate and shrink the latent, each within a trained subspace.
The contraction of the composed operator, the largest factor by which one step can stretch an error, therefore has a closed form and is below one from initialization onward.
The observables are learned through the rollout itself, by a lift that copies no raw measurement of the robot or the scene into the latent.
We evaluate MoK on two simulated benchmarks and on a dexterous hardware platform, where the bank, the bound and the state-free lift each account for a distinct part of the result.
\end{abstract}

\begin{figure*}[t]
\vspace{0.5em}
\centering
\includegraphics[width=0.75\textwidth]{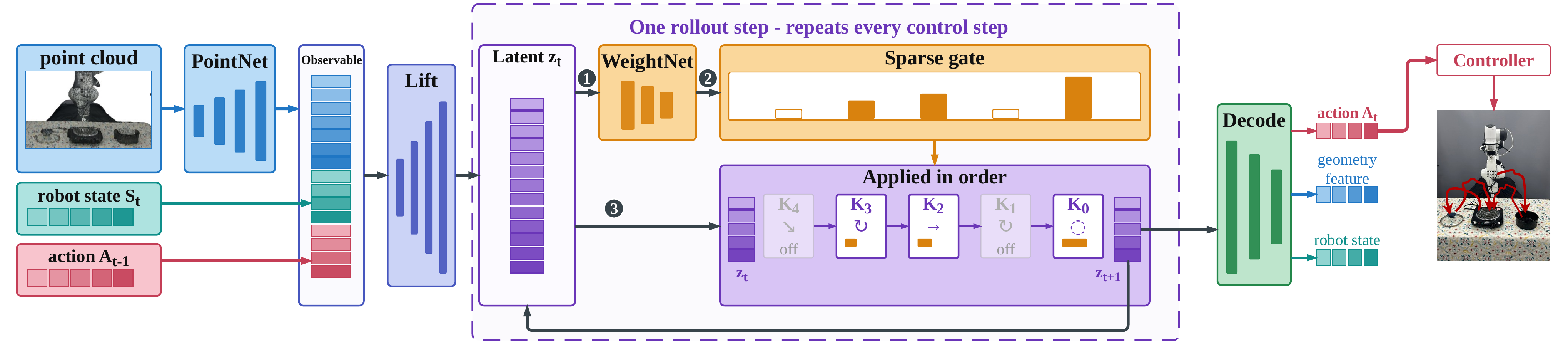}
\caption{Overview of MoK}
\label{fig:pipeline}
\end{figure*}

\section{Introduction}\label{sec:intro}
The Koopman operator \cite{koopman1931} -- the century-old Koopman theory which suggests that a linear operator can represent the evolution of nonlinear dynamical systems in an infinite-dimensional Hilbert space -- has recently become popular in robot learning \cite{shi2026koopman}.
In visuomotor policy learning, some works use Koopman operator to directly model various non-linear quantities related to manipulation tasks -- e.g. joint action and observation \cite{kubm2026}, object features ~\cite{korol2024}, observation to action mapping \cite{kodex2023,kumawat2024robokoop} -- while others use the operator as an auxiliary module to boost the internal operation of contemporary generative policy models such as diffusion and flow matching -- e.g. to regularize the visual encoder \cite{huang2025improving}, to infer latent actions for data efficiency \cite{bi2025imitation}, to give a residual corrector foresight \cite{gong2025robust}, or to decompose the generative ODEs \cite{yao2026koopmanflow}.
The first group of works are primarily motivated by interpretability, simplicity in computation, computational efficiency at inference time and sample efficiency that the use of Koopman operator offers to visuomotor policy learning process.
The second group of works however are motivated by Koopman theory's ability to address some of the issues faced by generative policy architectures \cite{wolf2025diffusionsurvey} -- e.g. slow iterative denoising that hurts real-time/contact-rich control \cite{yao2026koopmanflow}, the black-box nature and the lack of temporal coherence of the learned latent vectors \cite{kubm2026}, policies over-relying on low-dimensional robot states instead of visual task progress \cite{huang2025improving}.
\textbf{This paper belongs to the first group of work} where we are interested to leverage Koopman theory to learn high accuracy visuomotor policies with computational efficiency.

The major enabler of the usage of Koopman theory in current imitation learning (IL) research is the ability to learn the lifting function itself as a neural network jointly with the Koopman operator, as opposed to the classical EDMD that requires hand-picking of a dictionary of lifting functions \cite{williams2015edmd}.
However, we argue that \textbf{certain choices} in the process of this joint learning yield a linear operator that is not capable of robustly modeling the highly non-linear dynamics of complex, long-horizon visuomotor manipulation tasks, resulting in policy performance that are not comparable to the SOTA generative policies such as flow matching \cite{pi0_2024,ahmed2026trajectory} and diffusion \cite{diffusionpolicy2023,dp3}.
We identify three such choices.

\textbf{Firstly,} nearly all existing work learns a single Koopman operator for the entire task, whether that operator is the policy itself \cite{kodex2023,korol2024,kubm2026,kumawat2024robokoop} or an auxiliary module inside a generative policy \cite{huang2025improving,bi2025imitation,gong2025robust}, or one split by temporal frequency over the action sequence \cite{yao2026koopmanflow}.
This works for tasks that are smooth with no visual surprise, have short horizon, or have single-regime dynamics.
It works much less well when the system has genuine regime switches: contact/no-contact transitions, grasp/release events, occlusion boundaries, or anything where the visual feature stream has a discontinuity rather than a smooth drift.
A single global linear operator in a fixed lifted space is structurally a poor fit for that -- either a very high-dimensional lifting is needed, or a Koopman model with different operators for different modes of the task.
Furthermore, a single Koopman operator causes the residual errors in state prediction to grow over time on long-horizon tasks, and thereby drives the robot into out-of-distribution states from where it cannot recover.
A recent work \cite{kubm2026} introduces an event trigger to combat this, which detects a sharp divergence between the predicted and the observed visual features during an open-loop rollout, signalling that the scene or the goal has changed, at which point it retakes the observation and carries on open loop from there.
However, that trigger fires only on a sharp divergence, whereas drift is slow and produces no trigger, which leaves the arm quietly departing from the demonstrated distribution.
Using more than one operator per task addresses exactly this.
Formally known as the switched Koopman model \cite{peitz2019koopman,blischke2023switched}, it builds on a mature body of work on switched systems in theoretical control \cite{liberzon2003,daafouz2002}.
The IL research community has yet to explore a bank of operators selected by the regime of the task in visuomotor manipulation.

\textbf{Secondly,} the common practice in the IL literature is to fit the Koopman operator from the demonstration, e.g. through least squares or gradient descent, without imposing any constraint on its structure.
This may yield an operator whose eigenvalues fall outside the unit circle, so that a single step magnifies the error in the latent and the residual grows over an episode until the policy fails.
Classical works on Koopman theory repair the operator after it is fitted, by scaling every eigenvalue that falls outside the unit circle back onto it~\cite{lacy2003, mamakoukas2023stable, spectralclipping2026}.
However, that repair moves only the eigenvalues and leaves the eigenvectors exactly as the fit left them.
When these eigenvectors are far from orthogonal, the operator can still stretch an error for hundreds of steps before its eigenvalues settle the outcome~\cite{trefethen2005} -- which is precisely the regime an open-loop rollout lives in.
Alternatively it is possible to choose a parameterization that cannot produce such an eigenvalue in the first place~\cite{arjovsky2016, lezcanocasado2019, spectralnorm2018, s4_2022, lru2023}, and we explore this strategy in this paper.

\textbf{Thirdly,} the common practice for the design of the observables and the lifting function is to carry the raw measurements into the lifted vector itself, keeping the robot state and the previously issued command as a leading slice of the latent that the operator then advances~\cite{kubm2026}.
This is convenient, since the decoder can recover the command by reading a few coordinates back out and the operator is never asked to invent a quantity the robot already knows.
However, we argue that it is also what breaks the policy over a long horizon, because those raw coordinates are the ones that drift once a rollout leaves the demonstrated distribution, and sitting inside the latent they feed that drift into every later step.

We propose MoK, Mixture of Koopman, a Koopman-based visuomotor policy learning framework to address the issues resulting from the way the Koopman operator and observables are learned in the current literature.
MoK proposes three ideas to use Koopman theory more effectively in visuomotor policy learning: 1) consider the dynamics of long-horizon tasks consisting of different regimes as piecewise linear and learn a set of linear operators, instead of one single operator, to model the entire tasks; 2) ensure the contraction of operators, the largest factor by which one operator can stretch the difference between two vectors of observables, before training begins; 3) learn the observables through the operator itself, keeping no raw quantity among them -- the lift takes the scene geometry, the robot state and the previous command as its input, but what it produces is a purely lifted coordinate, as opposed to the state-inclusive lifting of existing methods.
These three choices allow MoK to learn operators that can be leveraged for learning policies for long-horizon tasks with many dynamic changes.
Extensive experiments, both in simulation and in the real world, show the performance of MoK against SOTA policy learning methods.
Our contributions are:
\begin{itemize}
\item We use learned point-cloud features as the visual and geometric content of the observables,
which we train through the operator itself (Section~\ref{sec:observable}).
\item We propose to consider a manipulation skill as piecewise linear and learn a set of Koopman operators, composed at every step by a gate (Section~\ref{sec:bank}).
\item We fix the contraction of the composed operator below one in closed form, before the first gradient step (Proposition~\ref{prop:cert}, Section~\ref{sec:cert}).
\end{itemize}

\section{Method} \label{sec:method}

\subsection{Preliminaries}\label{sec:prelim}

Koopman theory replaces the nonlinear map $F$ of a system with a linear operator $\mathcal{K}$ that acts on functions of the state instead of on the state itself~\cite{koopman1931},
\begin{equation*}
(\mathcal{K}f)(x) = f\bigl(F(x)\bigr) .
\end{equation*}
Here $f$ is any function of the state. Applying $\mathcal{K}$ to $f$ gives a new function whose value at $x$ is what $f$ returns one step later, at $F(x)$, so measurements of the system advance linearly under $\mathcal{K}$ although $F$ is nonlinear. That equation holds without approximation, but the space on which the dynamics become linear is infinite-dimensional. Since a policy runs in a finite-dimensional space, it picks finitely many functions of the observation, collects their values into a vector and advances it with a matrix. We call those functions the \textbf{observables}. The \textbf{lifting function}, or lift, is the map that produces them from an observation. A \textbf{latent} is the vector of their values at a time step $t$. A \textbf{Koopman operator} is a matrix that advances such a vector by one step. MoK learns the lift as a network, together with the matrix, fitting each to the other over a rollout of many time steps.

\textbf{Demonstration:} A demonstration of a task is a sequence of triples $(\mathcal{P}_t, S_t, A_t)$, one per time step of an episode that runs through hundreds of them. The point cloud $\mathcal{P}_t$ comes from a depth camera and covers the workspace. The robot state $S_t$ contains the arm's joint angles with the finger positions of the hand or the state of a parallel-jaw gripper. Its action $A_t$ is the setpoint that the low-level controller receives for those joints, which the observation at the next step carries as the previous action. In deployment MoK is given one such triple when the episode starts. The policy then runs open loop, which means that it produces all the later actions from that single observation.

\subsection{The MoK pipeline}

Figure~\ref{fig:pipeline} shows the parts of MoK in the order an episode uses them. When an episode starts, our point cloud encoder reduces the cloud to a visual feature. We concatenate it with the robot state and the previous action before the lift maps the result into the latent. From there the policy runs a loop. The gate, an MLP on the latent, gives a weight to each Koopman operator in the bank. That bank is the family of Koopman operators that MoK trains for one task. MoK applies the weighted operators one after another, which advances the latent by one time step. Our decoder maps the result to the action that the robot executes, while the next step of the loop starts from that same vector.

\subsection{From the point cloud to the latent}\label{sec:observable}
The lift needs the geometry of the scene as a vector. Our encoder $f_{\mathcal{P}}$ produces one in the form that point cloud policies use~\cite{dp3}, an MLP on each point followed by a mean over the points, and returns the visual feature $\phi_t = f_{\mathcal{P}}(\mathcal{P}_t) \in \R^{d_\phi}$ from a cloud that voxel downsampling has thinned to a fixed number of points. $f_{\mathcal{P}}$ is trained to produce the feature $\phi_t$ that the lift uses to create the observables, whereas the Koopman operators are fitted to those observables and never to $\phi_t$ itself. We then concatenate $\phi_t$, the robot state and the previous action into the observation $\xi_t$, which the lift $g$ maps into a wider space,
\begin{equation}
\xi_t = \bigl(\phi_t,\, S_t,\, A_{t-1}\bigr) \in \R^{d_\xi} ,
\quad
z_t = g(\xi_t) \in \R^{d_z} ,
\quad
d_z > d_\xi . \label{eq:lift}
\end{equation}
Coordinates of the latent $z_t$ are the observables of this policy. By \eqref{eq:lift} it has more coordinates than the observation, because a nonlinear task can become linear only on a rich enough space of functions. None of those coordinates is a raw quantity such as a joint angle or a point coordinate, because $g$ produces every one of them as a learned function of those quantities, and we call such a lift state-free.

\subsection{The bank of Koopman operators}\label{sec:bank}
The Koopman policies we compare against fit one matrix $K$ for a whole task~\cite{kodex2023,korol2024,kubm2026}. Writing $z_h$ for the latent after $h$ steps of an episode, such a policy advances
\begin{equation}
z_h = K z_{h-1} = K^{h} z_0 \label{eq:advance}
\end{equation}
from the latent $z_0$ of the initial observation. In \eqref{eq:advance} the policy decodes an action out of $z_h$ at each step. Because the single operator is applied at every step, it needs to learn the dynamics of the whole task, which can consist of one regime or of several, and that makes the learning harder. Instead, we assume that each regime may require a different operator, which means that a long-horizon task needs multiple operators. The question is then how to train one operator per regime, since that seems to need a segmentation of the task into subtasks. A gate learns the composition of the operators with sparse weights, without any explicit segmentation. That gives one more advantage, because a motion in a fine manipulation task may require several dynamics at once, and such a regime then automatically receives contributions from several operators, according to its complexity.

\textbf{Operator as a change of basis:} Each operator $K_j$ rotates the latent $z$ in a set of planes and shrinks it. Those planes differ from one operator to another, and the columns of an orthonormal matrix $P_j$, with $P_j^{\top} P_j = I$, span them: the first two columns span the first plane, the next two columns span the second plane, and so on, and for that reason $d_z$ is even. To apply $K_j$ to $z$, we first multiply $z$ by $P_j^{\top}$ to express it in the coordinates of $K_j$, then by a block-diagonal matrix $D_j$ that rotates plane $m$ by the angle $\sigma_{jm}$ and shrinks all coordinates by the same radius $r_j \in (0,1)$, and finally by $P_j$ to return the result to the standard basis. The linear part of $K_j$ is therefore
\begin{equation}\label{eq:planes}
\begin{aligned}
\widehat{K}_j &= P_j\, D_j\, P_j^{\top}, &
D_j &= r_j \bigoplus_{m=1}^{d_z/2} R(\sigma_{jm}), \\
P_j^{\top} P_j &= I, &
R(\sigma) &=
\begin{bmatrix}
  \cos\sigma & -\sin\sigma \\
  \sin\sigma & \phantom{-}\cos\sigma
\end{bmatrix} .
\end{aligned}
\end{equation}
In \eqref{eq:planes} the direct sum $\bigoplus$ places one $2 \times 2$ rotation per plane along the diagonal of $D_j$. A vector that lies in one of these planes stays in that plane after $\widehat{K}_j$ is applied, and for that reason the planes are called the invariant planes of $\widehat{K}_j$~\cite{korda2018}. Accordingly, the eigenvalues of $\widehat{K}_j$ are $r_j e^{\pm i \sigma_{jm}}$, where the modulus $r_j$ is the shrinking and the angle $\sigma_{jm}$ is the rotation of plane $m$. MoK trains the basis $P_j$, the rates $\sigma_j$ and the radius $r_j$, three quantities that together fix every value of $\widehat{K}_j$ and are trained together with the lift, because the latent itself changes during training. The basis is trained as $P_j = e^{A_j}$ with $A_j$ a skew matrix, because the exponential of a skew matrix is orthogonal for any $A_j$, hence training can change $A_j$ freely while $P_j$ remains a valid basis with no constraint to enforce. Learning $A_j$ chooses the subspace in which the operator acts, learning $\sigma_j$ chooses how fast each plane rotates, and learning $r_j$ chooses how strongly it shrinks, hence each operator learns the dynamics of the task in a different subspace of $\R^{d_z}$.

\textbf{Operator as a flow:} Because the gate applies each operator only in part at a step, we need $K_j$ at any fraction $a$ between none of its motion and all of it, obtained by writing $K_j$ as the matrix exponential of a generator $X_j$,
\begin{equation}\label{eq:flow}
K_j(a) = e^{a X_j} ,
\qquad
K_j(0) = I ,
\qquad
K_j(1) = K_j .
\end{equation}
In \eqref{eq:flow} the generator $X_j$ fixes what the operator does, while the fraction $a \in [0,1]$ sets how much of it is applied, from nothing at $a = 0$ to the full operator at $a = 1$. That generator has three trained parts,
\begin{equation}\label{eq:twist}
\begin{aligned}
X_j &=
\begin{bmatrix}
  \log(r_j)\, I + \Omega_j & v_j \\[3pt]
  \mathbf{0}^{\top} & 0
\end{bmatrix} \in \R^{(d_z+1) \times (d_z+1)} , \\
\Omega_j &= P_j \Bigl(\, \bigoplus_{m=1}^{d_z/2} \sigma_{jm}\, R(\tfrac{\pi}{2}) \Bigr) P_j^{\top} .
\end{aligned}
\end{equation}
In \eqref{eq:twist} the first part, $\log(r_j)\, I$, produces the shrinking by the radius $r_j$, kept inside $(0,1)$ by a sigmoid. Its second part, $\Omega_j$, produces the rotations of \eqref{eq:planes}, since exponentiating the block $\sigma_{jm} R(\tfrac{\pi}{2})$ gives the rotation $R(\sigma_{jm})$. Together the two give $e^{\log(r_j) I + \Omega_j} = \widehat{K}_j$. Its third part, the translation $v_j$, lets the operator shrink $z$ toward a point other than the origin, and because a translation adds a vector instead of multiplying by a matrix, $X_j$ has one extra row and column that act on a constant coordinate equal to one appended to $z$. We write $\tilde{z} = [\,z^{\top},\, 1\,]^{\top} \in \R^{d_z+1}$ for that vector. At a fraction $a$ the linear part of $K_j(a)$ is $r_j^{a} P_j \bigl(\bigoplus_m R(a\sigma_{jm})\bigr) P_j^{\top}$, that is, the same planes with each angle scaled by $a$, while the contraction factor becomes $r_j^{a}$. We write the bank as $\{K_0, \dots, K_J\}$, where $K_0$ is the shrinking alone, with no rotation and no translation.

\subsection{The gate and the composed operator}\label{sec:step}

At each step the gate $\gamma$, an MLP that takes $z$ alone as input, decides how much of each operator to apply by returning one weight per operator,
\begin{equation}
w = \gamma(z) = \sparsemax\bigl(\eta(z)/\tau\bigr) \in \simplex . \label{eq:gate}
\end{equation}
In \eqref{eq:gate} a network $\eta$ scores each operator, $\tau$ is a temperature, and sparsemax maps the scores to weights that are non-negative and sum to one~\cite{sparsemax2016,entmax2019}. Sparsemax, unlike a softmax, sets some weights to zero and thereby leaves the corresponding operators out of the step. Applying the operators one after another, each by the fraction that its weight gives, yields the composed operator
\begin{equation}
K(w) = K_0(w_0)\, K_1(w_1) \cdots K_J(w_J) ,
\quad
\tilde{z}_{h+1} = K(w_h)\, \tilde{z}_h . \label{eq:step}
\end{equation}
In \eqref{eq:step} the vector $w_h$ is the gate output at step $h$, whose coordinate $w_j$ is the fraction $a$ of \eqref{eq:flow} applied to $K_j$. The latent $z_{h+1}$ is the first $d_z$ coordinates of $\tilde{z}_{h+1}$. The weights change from step to step, hence a rollout multiplies a different composed operator at each step, and because matrix products do not commute, the order of those compositions along the rollout matters. A regime of the task is thus a sequence of such compositions.

\subsection{The contraction of the composed operator}\label{sec:cert}

An error in the latent at one step is multiplied by the composed operator at every later step, so we bound the contraction of every composed operator, the largest factor by which it can stretch a vector. For a single operator, the linear part of $K_j(a)$ is a positive number $r_j^{\,a}$ times an orthogonal matrix that rotates $z$ without changing its length. A product of such matrices has the same form, because the numbers multiply and the orthogonal matrices compose into another orthogonal matrix. Any composed operator therefore has that form for any weights the gate produces, with its stretch known in closed form. Writing $\widehat{K}(w)$ for the linear part of $K(w)$ and $\norm{\cdot}_2$ for the spectral norm, which is that largest factor, we state the bound.
\begin{proposition}[the contraction of every operator the gate can compose]\label{prop:cert}
For every $w \in \simplex$,
\begin{equation}
\bignorm{\widehat{K}(w)}_2 = \prod_{j=0}^{J} r_j^{\,w_j} \;\le\; \max_{j} r_j \;<\; 1 . \label{eq:cert}
\end{equation}
\end{proposition}
\begin{proof}
By \eqref{eq:twist}, the linear part of $K_j(w_j)$ is $r_j^{\,w_j} e^{w_j \Omega_j}$, and that of $K_0(w_0)$ is $r_0^{\,w_0} I$. Since the linear part of a product of affine maps is the product of their linear parts, and scalars commute with matrices,
\begin{equation*}
\widehat{K}(w) = \Bigl(\prod\nolimits_{j=0}^{J} r_j^{\,w_j}\Bigr)\, e^{w_1 \Omega_1} \cdots e^{w_J \Omega_J} .
\end{equation*}
Each $e^{w_j \Omega_j}$ is orthogonal because $\Omega_j$ is skew, so their product preserves length. The spectral norm of $\widehat{K}(w)$ is then the scalar in front, which proves the equality. Because $w$ is non-negative and sums to one, $\sum_j w_j \log r_j \le \max_j \log r_j$, and exponentiating gives the first inequality. The last inequality holds because every $r_j$ lies in $(0,1)$.
\end{proof}

Because \eqref{eq:cert} holds at every point of the simplex, over $h$ steps the linear parts multiply to a matrix of spectral norm at most $(\max_j r_j)^{h}$, under which an error in the latent shrinks geometrically along a rollout. In the language of switched linear systems, the Euclidean norm is a common Lyapunov norm for this family of matrices, with joint spectral radius $\max_j r_j$~\cite{jungers2009,liberzon2003}. Because each radius is below one at every point of training, the bound holds throughout training. Outside the bound lie two things, both stated in Section~\ref{sec:limitations}: a perturbation large enough to change the gate weights, since the gate reads the latent and the update $z \mapsto K(\gamma(z))\, z$ is then nonlinear in $z$, and the size of the latent, since the translation moves the latent without stretching it.

\subsection{The decoder and the training objective}\label{sec:decoder}

Our decoder $D$ maps $z$ back to the three blocks of the observation with one head per block, $D_\phi$, $D_q$ and $D_A$, and at step $h$ the robot executes $\hat{A}_h = D_A(z_h)$. Its heads for the visual feature and the robot state make the latent describe the scene and the robot as well as the action. All three heads are spectrally normalized~\cite{spectralnorm2018} to stop $D$ from magnifying an error that the bound of \eqref{eq:cert} has kept small. All five networks, $f_{\mathcal{P}}$, $g$, the bank, $\gamma$ and $D$, are fitted jointly on rollouts.\label{sec:train} A training example starts from $z_0 = g(\xi_t)$ at some step $t$ of a demonstration and rolls it forward through $H$ compositions, writing $z_h$ for the result after $h$ of them, because supervising a single transition would leave most of the episode out of the loss. The prediction term compares what $D$ decodes along that rollout with what the demonstration recorded,
\begin{equation}
\mathcal{L}_{\mathrm{pred}} = \frac{1}{H} \sum\nolimits_{h=1}^{H} \sum\nolimits_{b}
  \frac{\alpha_b}{d_b}\, \bignorm{D_b(z_h) - \xi^{\,b}_{t+h}}^2 . \label{eq:block}
\end{equation}
In \eqref{eq:block} the index $b$ runs over the blocks, with $D_b$ the head, $\alpha_b$ the weight and $d_b$ the width of each, where the division by $d_b$ stops a wide block from dominating the sum. This term alone trains the action head. Three further terms shape the latent, the visual feature and the bank,
\begin{align}
\mathcal{L}_{\mathrm{lat}} &= \frac{1}{H} \sum\nolimits_{h=1}^{H}
  \bignorm{z_h - \bar{z}_{t+h}}^2 \big/ \bignorm{\bar{z}_{t+h}}^2 ,
\label{eq:lat} \\
\mathcal{L}_{\mathrm{geo}} &= \frac{1}{d_\phi} \sum\nolimits_{c=1}^{d_\phi}
  \max\bigl(0,\; s_\star - \stdev[\phi_c]\bigr) ,
\label{eq:geo} \\
\mathcal{L}_{\mathrm{sep}} &= \frac{1}{J(J-1)} \sum\nolimits_{i \neq j} \cos^2\!\left(\Omega_i, \Omega_j\right) . \label{eq:sep}
\end{align}
The latent term \eqref{eq:lat} asks the rolled $z_h$ to match $\bar{z}_{t+h} = \sg[\,g(\xi_{t+h})\,]$, the lift of the observation $h$ steps later, where the stop-gradient $\sg$ freezes that reference because otherwise the lift could reach a perfect score by sending all observations to a single point, and the division by the size of the reference keeps the error relative to it. The hinge \eqref{eq:geo} penalizes the encoder when the spread of a channel $c$ of $\phi$ across a batch falls below $s_\star$, and thereby stops the encoder from collapsing a channel to a constant. The separation term \eqref{eq:sep} is the mean squared cosine between pairs of generators $\Omega_i$ and $\Omega_j$, which is zero when they are orthogonal and one when they coincide, and so keeps the operators from converging to the same planes and rates. MoK minimizes the weighted sum
\begin{equation}
\mathcal{L} = \mathcal{L}_{\mathrm{pred}}
 + \lambda_{\mathrm{lat}} \mathcal{L}_{\mathrm{lat}}
 + \lambda_{\mathrm{geo}} \mathcal{L}_{\mathrm{geo}}
 + \lambda_{\mathrm{sep}} \mathcal{L}_{\mathrm{sep}} , \label{eq:loss}
\end{equation}
In \eqref{eq:loss} each $\lambda$ weights one of the shaping terms.


\section{Experiments}\label{sec:experiments}

\begin{figure}[!b]
\centering
\includegraphics[width=0.85\columnwidth]{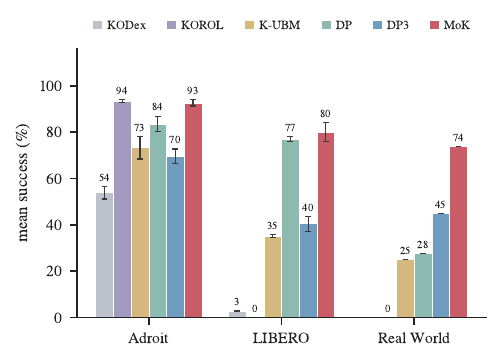}
\caption{For each environment, we average the success rates of its tasks. Real World is scored on
the whole task.}
\label{fig:avg}
\end{figure}

\begin{figure}[!t]
\centering
\includegraphics[width=0.88\columnwidth]{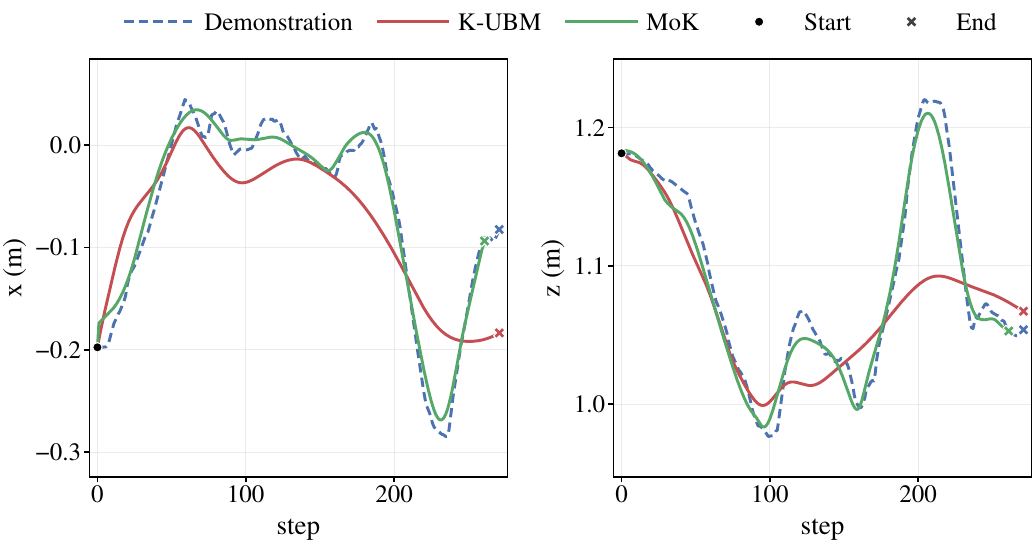}
\caption{For one held-out mug microwave episode, we plot the demonstrated end-effector path and
what each Koopman policy produced from the same initial condition.}
\label{fig:traj}
\end{figure}

\subsection{Experimental Setup}\label{sec:protocol}

\textbf{Tasks:} We evaluate MoK on seven simulated tasks from two benchmarks.
Adroit~\cite{rajeswaran2018dapg} serves as the short-horizon benchmark, in which a $24$-DoF anthropomorphic five-fingered hand performs door opening, hammering, and object relocation.
LIBERO~\cite{libero2023}, built on robosuite~\cite{robosuite2020} -- a Franka arm with a parallel-jaw gripper -- serves as the long-horizon benchmark.
We consider four tasks from LIBERO: bowl center, book caddy, mug microwave, and both moka.
Table~\ref{tab:main} reports the horizon of each task. We use $50$ demonstrations per task for both simulation benchmarks. LIBERO provides demonstration for each task, while we collect demonstration for Adroit environment using DAPG~\cite{rajeswaran2018dapg} RL agent. We also run experiment on a physical robot, on the four tasks of Figure~\ref{fig:montage}.
A Franka FR3 arm with an Inspire hand works at a table under a single agent-view camera, with the objects of a task laid out on the table in front of it. For the real-world experiments, we collect 25 demonstrations per task teleoperating through a SpaceMouse. 
In cereal pouring ($374$ steps) the arm grasps a cereal bowl and pours its contents onto a plate.
In pipe inserting ($384$) it grasps a blue pipe and inserts it into a holder whose insertion point must be located precisely.
Cup stacking ($524$) sets out three cups, of which the arm stacks the outer two into the center cup one after the other.
Kitchen preparation ($630$) requires a pot on the stove and then the lid on the pot.
Cup stacking and kitchen preparation each run in two subtasks.
Figure~\ref{fig:real} scores the first subtask of each as well as the whole task.

\begin{table*}[t]
\vspace{1em}
\caption{Success rates (\%) on all simulated tasks. Three training seeds per method, each evaluated with three seeds of $100$ episodes. Values are mean $\pm$ one standard deviation over the resulting nine runs. Best in \textbf{bold}, second best \underline{underlined}.}
\label{tab:main}
\centering
\footnotesize
\renewcommand{\tsk}[1]{#1}          
\setlength{\tabcolsep}{5pt}
\setlength{\aboverulesep}{0pt}      
\setlength{\belowrulesep}{0pt}
\renewcommand{\arraystretch}{1.3}
\begin{tabular}{@{}llr ccc cc >{\columncolor{mokbg}}c}
\toprule
 & & & \multicolumn{3}{c}{Koopman-based} & \multicolumn{2}{c}{Diffusion-based} & \\
\cmidrule(lr){4-6}\cmidrule(lr){7-8}
suite & task & horizon
 & KODex~\cite{kodex2023} & KOROL~\cite{korol2024} & K-UBM~\cite{kubm2026}
 & DP~\cite{diffusionpolicy2023} & DP3~\cite{dp3} & \textbf{MoK (ours)} \\
\midrule
\multirow{3}{*}{Adroit}
& \tsk{door}     & 128 & \resbest{100.0}{0.0} & \resbest{100.0}{0.0}  & \res{85.3}{5.4}      & \res{98.7}{0.9} & \ressecond{98.9}{1.6} & \resbest{100.0}{0.0} \\
& \tsk{hammer}   & 60  & \res{31.0}{3.7}      & \ressecond{99.0}{0.0} & \resbest{100.0}{0.0} & \res{94.4}{0.8} & \res{98.9}{1.6}       & \resbest{100.0}{0.0} \\
& \tsk{relocate} & 67  & \res{30.7}{4.5}      & \resbest{81.7}{1.9}   & \res{34.7}{9.3}      & \res{57.8}{8.4} & \res{11.1}{6.3}       & \ressecond{78.3}{3.7} \\
\midrule
\multirow{4}{*}{LIBERO}
& \tsk{bowl center}   & 164 & \res{8.0}{0.0} & \res{0.0}{0.0} & \ressecond{97.7}{0.5} & \res{97.3}{1.3}       & \res{86.3}{3.3}       & \resbest{100.0}{0.0} \\
& \tsk{book caddy}    & 259 & \res{2.7}{0.5} & \res{0.0}{0.0} & \res{43.3}{1.7}       & \ressecond{74.0}{0.8} & \res{4.3}{1.2}        & \resbest{74.3}{4.1} \\
& \tsk{mug microwave} & 449 & \res{0.0}{0.0} & \res{0.0}{0.0} & \res{0.0}{0.0}        & \res{62.7}{0.5}       & \ressecond{67.0}{7.0} & \resbest{68.0}{6.6} \\
& \tsk{both moka}     & 517 & \res{0.0}{0.0} & \res{0.0}{0.0} & \res{0.0}{0.0}        & \ressecond{74.7}{1.3} & \res{4.3}{1.6}        & \resbest{78.0}{5.9} \\
\midrule
\multicolumn{3}{@{}l}{average (7 tasks)} & $24.6$ & $40.1$ & $51.6$ & \underline{$79.9$} & $53.0$ & $\mathbf{85.5}$ \\
\bottomrule
\end{tabular}
\end{table*}

\textbf{Baselines:} We compare MoK against three Koopman-based policies—KODex~\cite{kodex2023}, KOROL~\cite{korol2024}, and K-UBM~\cite{kubm2026}—and two generative policies—Diffusion Policy~\cite{diffusionpolicy2023} and DP3~\cite{dp3}. MoK and the other Koopman-based policies operate open-loop, using only the observation at the initial state of each episode, while the two generative policies run closed-loop following their published protocols. KODex is excluded from the real-world experiments because it requires online object-state observations that are unavailable in our physical setup~\cite{kodex2023}. In addition to success rate, we measure per-query inference time and quantify arm-motion smoothness using jerk.

\begin{table*}[!t]
\sbox{\tabEnc}{\footnotesize\setlength{\tabcolsep}{3pt}%
\begin{tabular}{@{}lcc@{}}
\toprule
encoder input & params & success (\%) \\
\midrule
\shortstack[l]{agentview RGB,\\ResNet-18}    & $11.2$M & $41.3 \pm 4.2$ \\
\shortstack[l]{point cloud,\\PointNet (MoK)} & $75.6$K & $\mathbf{74.3 \pm 4.1}$ \\
\bottomrule
\end{tabular}}%
\sbox{\tabObs}{\footnotesize\setlength{\tabcolsep}{3pt}%
\begin{tabular}{@{}llc@{}}
\toprule
operator & observable contents & success (\%) \\
\midrule
bank, $J{=}4$ (MoK) & learned lift only & $\mathbf{68.0 \pm 6.6}$ \\
\midrule
one $K$ & learned lift only & $25.3 \pm 5.8$ \\
one $K$ & \shortstack[l]{learned lift +\\raw state + action} & $7.7 \pm 2.3$ \\
\bottomrule
\end{tabular}}%
\setlength{\panelGap}{1.2em}%
\setlength{\figW}{\dimexpr\textwidth-\wd\tabEnc-\wd\tabObs-2\panelGap\relax}%
\centering
\begin{minipage}[t]{\figW}\vspace{0pt}\centering
  \includegraphics[width=0.9\linewidth]{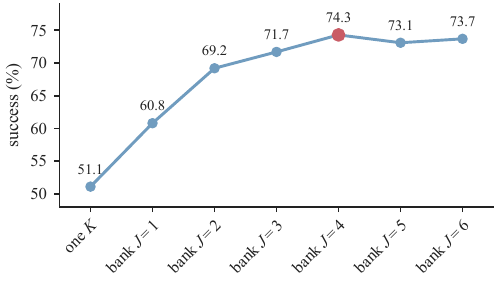}
  \setcounter{figure}{4}
  \captionof{figure}{We replace only the operator, on book caddy.}
  \label{fig:ablation}
\end{minipage}\hspace{\panelGap}%
\begin{minipage}[t]{\wd\tabEnc}\vspace{0pt}\centering
  \caption{\scriptsize Swapping the point cloud for an agentview RGB frame, for book caddy at a fixed bank of $J = 4$.}
  \label{tab:encoder}
  \usebox{\tabEnc}
\end{minipage}\hspace{\panelGap}%
\begin{minipage}[t]{\wd\tabObs}\vspace{0pt}\centering
  \caption{\scriptsize We vary what the lift copies into the observables on mug microwave.}
  \label{tab:observable}
  \usebox{\tabObs}
\end{minipage}
\end{table*}
\textbf{Training and evaluation protocol:} For Table~\ref{tab:main}, each policy is trained with three random seeds. For simulation, the best checkpoint from each training run is selected for full evaluation and evaluated with three evaluation seeds of $100$ episodes each. All Koopman-based policies encode the observation once at the initial state and then execute open-loop for the full task horizon, with performance measured using the official benchmark criteria. For MoK, training supervises an $H$-step rollout starting from an arbitrary demonstration frame, with $H$ set to one-third of the longest demonstration for the corresponding task. We use a fixed bank of five $(J = 4)$ Koopman operators for every task in both simulation and real-world experiments (Sec.~\ref{sec:bank}), as this configuration achieves the highest success rate in the ablation sweep in Figure~\ref{fig:ablation}. In the real-world experiments, each policy is evaluated over $20$ rollouts per task.

\subsection{Simulation Experiments}
\begin{figure}[!b]
\centering
\includegraphics[width=0.95\columnwidth]{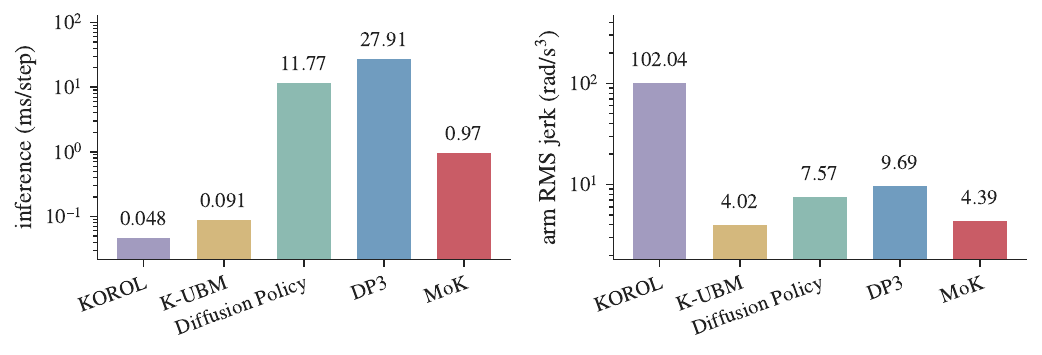}
\setcounter{figure}{3}            
\caption{Inference cost per time step and arm RMS jerk, one bar per method. Both scales are
logarithmic.}
\label{fig:cost}
\end{figure}
\setcounter{figure}{5}            

In Table~\ref{tab:main}, we report task-level success rates, while Figure~\ref{fig:avg} summarizes average performance within each environment. On the three short-horizon Adroit tasks, KOROL and MoK achieve the highest overall performance, with KOROL attaining a higher average success rate, while DP3 records the lowest success rate among the six methods on object relocation. These results suggest that a single Koopman operator can suffice for short-horizon tasks, where prediction errors have limited time to accumulate. MoK, however, has fewer steps to learn stable operator combinations, making sparse-gate optimization more challenging. Nevertheless, MoK remains competitive with KOROL across the Adroit tasks.

On the four long-horizon LIBERO tasks MoK reaches the highest success rate, KOROL completes no episode of any of them, and K-UBM falls from most episodes of the shortest task to none of the two longest.
Figure~\ref{fig:traj} shows what that difference looks like on one held-out mug microwave episode, where the demonstrated end-effector path is drawn alongside what each Koopman policy produced from the same initial condition.
MoK follows the demonstration in both coordinates, while K-UBM reproduces the mean of the demonstrated behavior instead of the behavior itself, drifting substantially in $x$ and further still in $z$.
The difference comes from the way the two policies build the operator that advances each step.
K-UBM advances one operator fitted for the whole task, whereas MoK composes each step out of its bank through a sparse gate, an MLP that gives every operator a weight.
Different Koopman operators therefore cover different regimes, and the composed operator changes when the robot enters a different dynamical regime.
Table~\ref{tab:spectral} audits every Koopman policy operator alongside ours.
Every published operator has a spectral radius above one and compounds that factor to between one and four orders of magnitude over an episode.
Our bank stays below one, with no departure from normality to stretch an error while its spectrum stays small, and the operators that our gate composed never crossed the ceiling that Section~\ref{sec:cert} describes.

\subsection{Real World Experiments}

\begin{figure}[!tb]
\vspace{0.8em}
\centering
\includegraphics[width=0.85\columnwidth]{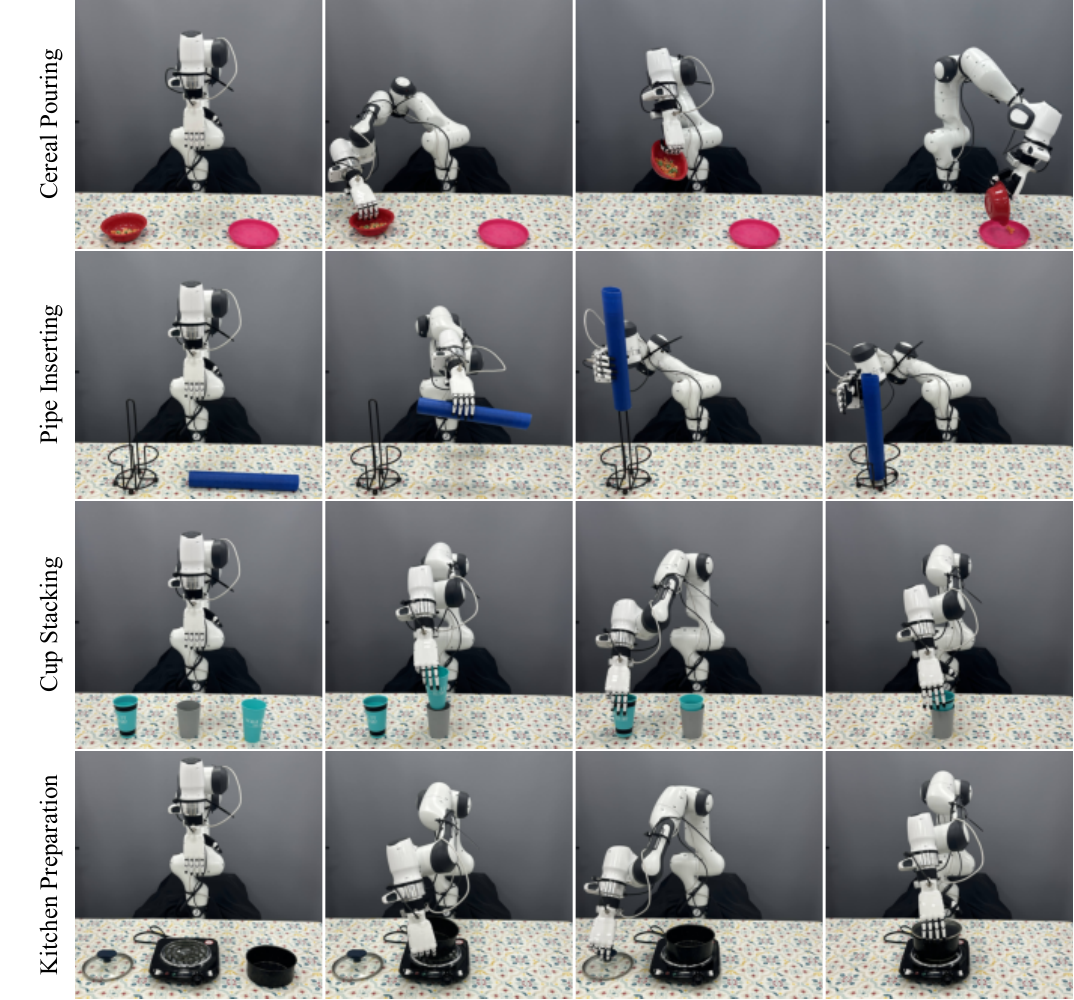}
\caption{These are the four tasks that we run on the physical robot.}
\label{fig:montage}
\end{figure}

\begin{figure}[!tb]
\centering
\includegraphics[width=0.88\columnwidth]{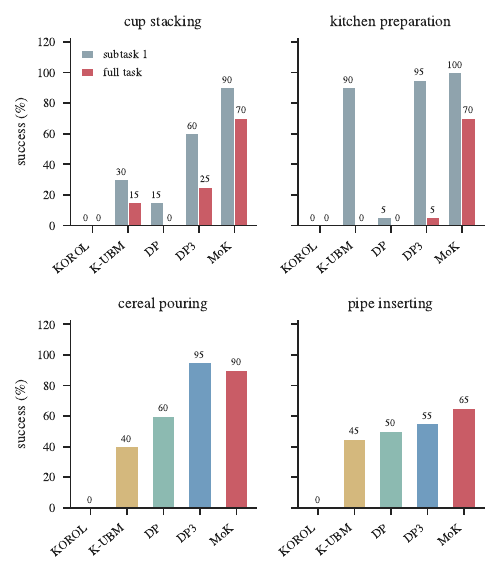}
\caption{On hardware we score every method over its rollouts, and the two multistage tasks carry
a score for the first subtask and one for the whole task.}
\label{fig:real}
\end{figure}

Figure~\ref{fig:real} reports the success rate of each baseline polices.
DP3 and MoK are close on the two single-stage tasks (Cereal Pouring and Pipe Inserting), while on the two multistage tasks (Cup Stacking and Kitchen Preparation) MoK completes the whole task far more often than any baseline and is the only method to finish either on most of its rollouts.
The first-subtask bars show where the others are lost: K-UBM and DP3 clear the first subtask of kitchen preparation on nearly every rollout, and almost none ends with the lid on the pot.
Cup stacking separates the same way. This degradation is consistent with compounding errors over the longer horizon, which increasingly affect execution of the second subtask.
Figure~\ref{fig:cost} sets the cost of one time step against the smoothness of the motion.
Our policy costs more than KOROL and K-UBM, but reaches a higher success rate than both on every long-horizon task of Table~\ref{tab:main} and every physical task of Figure~\ref{fig:real}, and departs less from the demonstration in Figure~\ref{fig:traj}.
On the smoothness scale it produces less arm jerk than Diffusion Policy, DP3 and KOROL, and about as much as K-UBM.

\subsection{Ablations}

In each ablation, we replace one part of MoK while keeping the remaining parts unchanged.
All runs use $50$ demonstrations from a long-horizon task under the protocol above, with three training seeds scored on three evaluation seeds of $100$ episodes each.
Our observables contain only the lifted coordinates, no raw states and actions.
K-UBM and the other state-inclusive methods concatenate the robot state and the previous action into the observables instead.
Table~\ref{tab:observable} compares the two formulations using a single $K$.
The state-inclusive policy performs substantially worse, because its raw entries drift as soon as a rollout leaves the demonstrated distribution and the operator advances that drift with everything else.

Table~\ref{tab:encoder} replaces the point-cloud input with an agent-view RGB frame while keeping every other component unchanged.
Capacity does not explain the gap, since the image encoder carries far more parameters and still scores lower.
A point cloud gives the operator the geometry of the workspace whereas a pixel frame mixes that geometry with appearance. Figure~\ref{fig:ablation} replaces the bank with one identity-initialized $K$ that shares the encoder, the observables, the objective and the rollout with MoK, so the comparison turns on the operator alone.
A single $K$ applies the same map to the reach, the grasp and the carry, while the gate puts different mixture of operators in force in each dynamical regime.

\begin{figure}[!tb]
\vspace{0.8em}
\centering
\includegraphics[width=0.85\columnwidth]{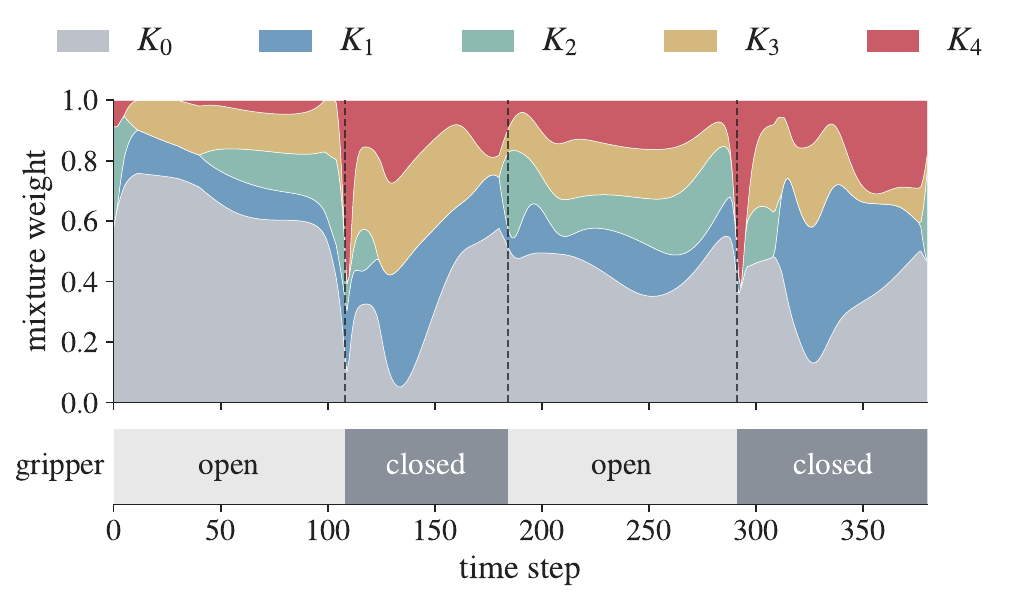}
\caption{Distribution of weights for one MoK rollout}
\label{fig:gate_weight}
\end{figure}

A regime of the task is therefore a sparse composition, whose active subset turns over where the task crosses into the next regime which Figure~\ref{fig:gate_weight} illustrates.
Splitting each episode into thirds, the weight on $K_0$ falls by more than half from the first third to the last, while the number of operators with a non-zero weight rises.
Because no phase label appears anywhere in the loss, a trained gate arrives at that division without supervision.

\begin{table}[!t]
\vspace{1em}
\caption{Spectral audit, with one row per operator family. Amplification is the mean compounded spectral-radius factor across tasks.}
\label{tab:spectral}
\centering
\footnotesize
\setlength{\tabcolsep}{6pt}
\setlength{\aboverulesep}{0pt}
\setlength{\belowrulesep}{0pt}
\renewcommand{\arraystretch}{1.3}
\begin{tabular}{@{}lcc@{}}
\toprule
operator family & $\bar{\rho}(K)$ & amplification \\
\midrule
KODex~\cite{kodex2023} & $1.014$ & $8.1$ \\
KOROL~\cite{korol2024} & $1.050$ & $2.0\times10^{4}$ \\
K-UBM~\cite{kubm2026}  & $1.011$ & $89$ \\
\rowcolor{mokbg}
\textbf{MoK (ours)}    & $\mathbf{0.9983}$ & $\mathbf{0.65}$ \\
\bottomrule
\end{tabular}
\end{table}

\vspace{-0.5em}
\section{Limitations}\label{sec:limitations}

MoK as we instantiate it here has three limitations. First, Proposition~\ref{prop:cert} bounds
each operator that the gate composes, but the gate depends on the latent, so the bound does not
extend to the deployed map; the same bound covers the linear part alone, and neither the
translation nor the size of the latent is constrained. Second, rebuilding the operator between
time steps addresses a change of regime and not an impact inside one step, for which
contact-explicit Koopman modeling may be needed~\cite{oneill2026koopman}. Third, because the
policy observes the scene once, an occlusion, a slipped grasp or a displaced object cannot enter
the latent, which may require event-triggered re-observation~\cite{kubm2026}, a residual
corrector~\cite{gong2025robust} or force sensing.

\vspace{-0.3em}
\section{Conclusion}

We introduced MoK, a visuomotor policy that composes its operator at every time step
from a bank of Koopman operators that we train together for one task. The gate chooses those
operators from the latent, and the contraction of every operator it composes is fixed under one before the
first gradient step. MoK learns its observables through the composed operator itself, with no raw
measurement of the robot or the object copied into the latent. Across simulated suites and
real-world tasks, the bank, the bound and the state-free observables each account for a distinct
part of the result, and each episode runs from a single observation taken at its start.

\bibliographystyle{IEEEtran}
\bibliography{refs}

\end{document}